\documentclass[conference]{IEEEtran}
\IEEEoverridecommandlockouts%

\usepackage[T1]{fontenc}
\usepackage{multirow}
\usepackage{amsmath}
\usepackage{amssymb}
\usepackage{newtxmath}%
\usepackage{graphicx}
\usepackage{cite}
\usepackage{booktabs}
\usepackage{xcolor}
\usepackage[hyphens]{url}%
\usepackage{flushend}%

\newif\ifanonymous \anonymousfalse

\newif\ifinterim \interimfalse

\newcommand{\nom}{\textless NOMINAL\textgreater}
\title{\LARGE \bf KART: Key-Value Adapter for Rig Transfer\\to Generalize a Driving VLA Across Vehicle Platforms}

\ifanonymous
\author{\parbox{\textwidth}{\centering Anonymous Authors}}
\else
\author{
	\parbox{\textwidth}{%
		\centering
		HyunSeo Jang$^{1}$ and Seung-Hyun Kong$^{1,*}$%
	}%
	\thanks{$^{1}$The authors are with the Cho Chun Shik Graduate School of Mobility, Korea Advanced Institute of
		Science and Technology (KAIST), Daejeon, Republic of Korea (e-mail: hsjang@kaist.ac.kr, skong@kaist.ac.kr).}%
	\thanks{$^{*}$Corresponding author.}%
}
\fi

\begin{document}

\bstctlcite{IEEEexample:BSTcontrol}
\maketitle
\thispagestyle{empty}
\pagestyle{empty}

\begin{abstract}
A vision-language-action driving model on another vehicle observes the road through a different camera rig. This
study investigated how much the released Alpamayo 2 Edge degrades in closed loop when only the camera rig changes, and
whether it can be adapted without target-vehicle recordings. At the reported inference latency, its scene score on
validation scenes decreased from 0.953 (passenger-vehicle rig) to 0.775 (truck rig) and 0.698 (bus rig). Neither image
reprojection nor supervised fine-tuning improved closed-loop driving. KART, a key-value adapter for rig transfer, adds a
low-rank correction to the cached keys and values read by the frozen action expert. Its 4.1M parameters learn from the
model's own best samples in simulation. With another truck's recordings added, KART raised the scene score on test
scenes with the truck rig from 0.670 to 0.732 and lowered the at-fault collision rate from 0.144 to 0.096. With an
unseen bus rig, the scene score increased from 0.657 to 0.710. KART reduced the displacement error by 37\% on held-out
scenes of that truck and, trained in simulation alone with randomized rigs, by 14\% on a real passenger vehicle with
a different camera configuration. The released model can thus be adapted without retraining.
\end{abstract}

\section{Introduction}

Vision-language-action (VLA) models have become a common approach to end-to-end autonomous
driving~\cite{simlingo,autovla,adathinkdrive,ar1}. Among them, Alpamayo 2 Edge~\cite{alpamayo2edge} combines a 2.45B
vision-language model with a 0.2B flow-matching action expert and is reported to run in 160--190\,ms on an automotive
computer~\cite{edgeblog}.

\begin{figure}[t]
\centering
\includegraphics[width=\columnwidth]{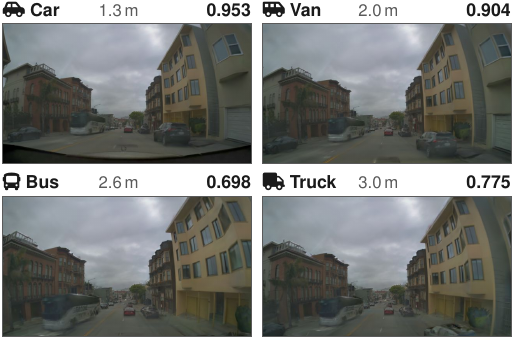}
\caption{\textbf{Cross-rig domain gap.} One instant of a reconstructed scene seen by the front wide camera of four camera
rigs in closed-loop simulation, with the camera height and the scene score of the released Alpamayo 2 Edge on the
validation scenes.}
\label{fig:teaser}
\end{figure}

The Alpamayo family was trained for passenger vehicles~\cite{physicalai,dastruck}, whereas the heavy truck of
TruckDrive~\cite{truckdrive} mounts its cameras higher and farther forward and uses different camera intrinsics. Modular driving software such as Autoware and Apollo emphasizes scalability across vehicle platforms~\cite{osadsp}. Alpamayo 2 Edge, in contrast, receives no camera calibration, so a change of the camera rig affects the model only through its images. Earlier studies retrain planners with synthesized views~\cite{vrdrive}, unify camera rigs for
perception~\cite{unidrive}, train driving VLAs on several camera rigs~\cite{xembdrive}, or fine-tune a driving VLA on
truck recordings and evaluate it in open loop~\cite{dastruck}. In robotics, policies generalize across embodiments through training on many embodiments~\cite{xvla,locoformer}, which requires retraining the model. To the best
of the authors' knowledge, no study has reported how much a released driving VLA degrades in closed loop with the
camera rig of another vehicle platform, or how to adapt it when recordings from that vehicle are unavailable
(Fig.~\ref{fig:teaser}).

\begin{figure*}[t]
\centering
\includegraphics[width=\textwidth]{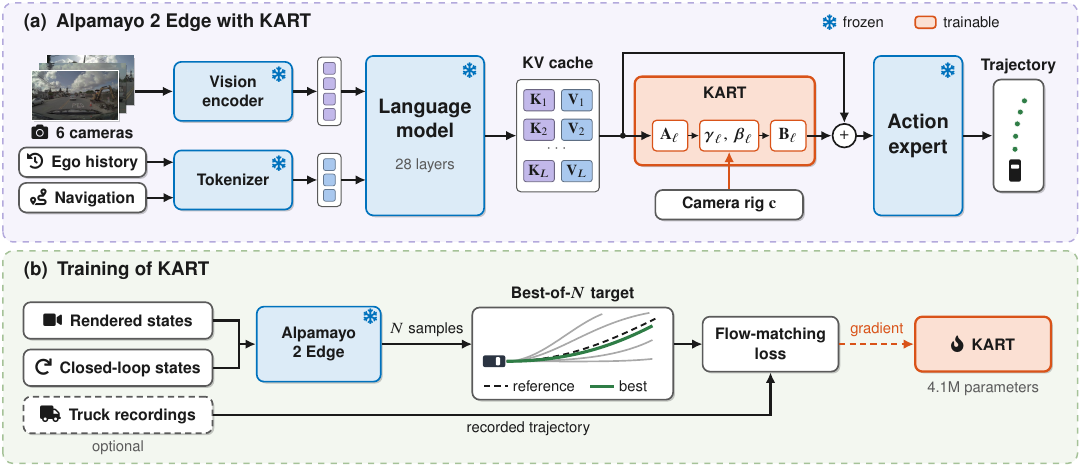}
\caption{\textbf{Architecture and training of KART.} (a) At every layer $\ell$, a low-rank correction conditioned on the
camera rig $\mathbf{c}$ is added to the keys $\mathbf{K}_\ell$ and values $\mathbf{V}_\ell$ that the action expert
attends to (KV cache). (b) For rendered and closed-loop states, the one of $N$ samples of the frozen model closest to
the reference path is the target of the flow-matching loss, and only KART is updated.}
\label{fig:arch}
\end{figure*}

This study investigated two questions: how much the closed-loop performance of the released Alpamayo 2 Edge degrades
when only the camera rig changes, with the camera intrinsics, vehicle body, and vehicle dynamics unchanged (the
\emph{cross-rig domain gap}~\cite{crossrig}), and whether the model can be adapted without recordings from the target vehicle. The model was evaluated in
AlpaSim~\cite{alpasim} on reconstructed real-world scenes, with each trajectory delivered after the reported inference
latency and with the cameras at the mounting positions of a passenger vehicle, a van, a truck, and a bus. It was also
evaluated on real truck recordings~\cite{truckdrive} and on recordings of a passenger vehicle with a different camera configuration.

\begin{figure}[t]
\centering
\includegraphics[width=\columnwidth]{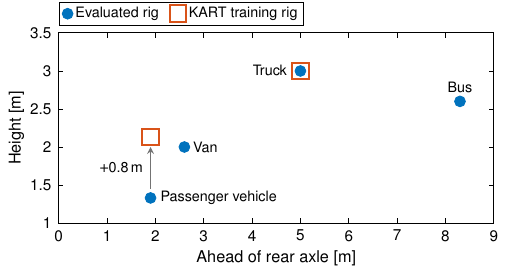}
\caption{\textbf{Front-camera positions of the camera rigs.} Evaluated rigs and the training rigs of KART (the truck rig, also pitched down by 6$^\circ$, and the passenger-vehicle rig raised by 0.8\,m), relative to the rear axle and the ground. Training and evaluation scenes
are disjoint.}
\label{fig:rigpos}
\end{figure}

This study further proposes KART, a \emph{key-value adapter for rig transfer} (Fig.~\ref{fig:arch}). The action expert
of Alpamayo 2 Edge accesses the camera images only through the keys and values cached by the language model. The
adapter adds a low-rank correction to this cache, while the vision-language model and the action expert remain frozen.
Its training target is the best of the model's own trajectory samples, for states rendered in other camera rigs and
for states that the model reaches in closed loop, so training does not depend on recordings from the target vehicle.
The main contributions of this study are summarized as follows:
\begin{enumerate}
\item The cross-rig domain gap of a released driving VLA is quantified in closed loop at the reported inference latency,
with the camera rigs of four vehicle platforms (Fig.~\ref{fig:rigpos}). The model is also evaluated in open loop on real truck recordings.
\item KART, an adapter with 4.1M parameters, is proposed. It can be trained in simulation alone, without recordings
from the target vehicle, and is disabled on the original vehicle. Trained also on recordings of another truck, it
raised the scene score on test scenes with the truck rig from 0.670 to 0.732 and lowered the at-fault collision rate
from 0.144 to 0.096. With an unseen bus rig, it raised the scene score on test scenes from 0.657 to 0.710. On
held-out scenes of that truck, it reduced the displacement error by 37\%, and on a real passenger vehicle with a different
camera configuration by 11\% (14\% when trained in simulation alone with randomized rigs).
\item The training target is shown to affect closed-loop performance: using reference paths instead of the model's own best samples as targets lowered the scene score of KART by 0.122, and neither supervised fine-tuning on recorded trajectories nor image
reprojection improved closed-loop driving.
\end{enumerate}

\section{Related Work}

\textbf{Driving VLAs.} Recent driving VLAs generate a trajectory from a vision-language
model~\cite{simlingo,autovla,adathinkdrive}. Alpamayo-R1~\cite{ar1} and its successors generate a Chain of Causation (CoC) reasoning trace and
then a trajectory from a flow-matching action expert, an architecture shared with robot policies such as
$\pi_{0.5}$~\cite{pi05}. Alpamayo~2~Edge~\cite{alpamayo2edge}, the compact member of this family, was evaluated with the
camera rig of its training vehicles.

\textbf{Camera rigs and vehicle platforms.} A driving model degrades when its sensor input changes, and a
common remedy is a representation shared across input domains. UniDrive~\cite{unidrive} projects the images of a
camera configuration to unified virtual cameras for 3D perception. VR-Drive~\cite{vrdrive} shows that viewpoint shifts
degrade end-to-end planners and trains the planner with views synthesized by feed-forward 3D Gaussian splatting. Bader
\emph{et al.}~\cite{crossrig} measure the cross-rig domain gap of perception models on identical scenes rendered with 14
camera rigs, and Azevedo \emph{et al.}~\cite{xembdrive} train driving VLAs on several datasets and study zero-shot
transfer to unseen camera rigs.

MVAdapt~\cite{mvadapt} and Wang \emph{et
al.}~\cite{diva} condition or train a planner on vehicle dynamics, which complements the camera rig studied here. For
heavy trucks, TruckDrive~\cite{truckdrive} provides real recordings, and Das \emph{et al.}~\cite{dastruck} adapt Alpamayo 1.5 to
Class 8 trucks with an adapt-then-steer strategy, that is, targeted fine-tuning of the action expert followed by Flow
Velocity Steering (FVS), a residual module that corrects the flow velocity, and evaluate in open loop. In contrast,
this study evaluates a released model in closed loop and adapts it without changing its weights.

\textbf{Adapters and conditioning of frozen models.} Low-rank adaptation (LoRA)~\cite{lora} and
prefix-tuning~\cite{prefixtuning} adapt a frozen transformer with few parameters, and Cartridges~\cite{cartridges}
trains a key-value cache by self-study, a context-distillation objective with the same frozen model as teacher. For
manipulation, D$^2$-VLA~\cite{d2vla} adds a gated adapter on cached key-value blocks, VLA-Adapter~\cite{vlaadapter} a
lightweight policy with Bridge Attention, and X-VLA~\cite{xvla} embodiment-specific soft prompts. Robustness to the
camera pose is obtained by camera conditioning with Pl\"ucker ray embeddings~\cite{knowyourcamera}, a cross-view action
consistency loss~\cite{cvac}, or novel view synthesis to the training viewpoint at test time~\cite{anycamvla}. KART also operates on the cached keys and values, but adapts a driving VLA to the camera rig. In closed-loop supervised fine-tuning (CL-SFT),
CAT-K~\cite{catk} and RoaD~\cite{road} roll a policy out in simulation while following, among several candidate
actions, the one closest to the recording, and fine-tune the policy on the states of these rollouts. Off-policy
reinforcement learning likewise reuses experience collected by earlier policies, and how it samples this experience
from the replay buffer affects learning speed and final performance, as shown for driving in the CARLA simulator~\cite{fer}. KART
applies the selection of CL-SFT to states rendered in other camera rigs and to closed-loop states of the released
model~\cite{dagger}, and trains only an adapter while the policy remains frozen.

\section{Problem}

\subsection{Alpamayo 2 Edge}
\label{sec:edge}

Alpamayo 2 Edge~\cite{alpamayo2edge} receives 22 frames of the last 2\,s from six cameras (front wide, front
telephoto, two cross, and two rear cameras), 20 past ego poses, and a navigation instruction. Its vision-language model
consists of a vision encoder and a language model with $L = 28$ layers, which first generates a short CoC reasoning trace
or, instead, the special token \nom~\cite{edgeblog}. The action expert, a transformer of the same depth, then
generates 64 pairs of acceleration and curvature by flow matching~\cite{flowmatching} in ten Euler steps, and a unicycle
model integrates them into a trajectory of 6.4\,s. At every Euler step and layer $\ell$, the action expert attends to
the keys $\mathbf{K}_\ell$ and values $\mathbf{V}_\ell$ that the language model cached at the same layer. This cache is
the only path from the camera images to the trajectory.

\subsection{Cross-Rig Evaluation}
\label{sec:protocol}

AlpaSim~\cite{alpasim}, a neural reconstruction-based simulator, replays PhysicalAI-AV drives~\cite{physicalai} as
closed-loop scenes: a neural renderer generates the camera images at the simulated pose, the model returns a trajectory,
a model predictive controller tracks it, and the other road users are replayed from the log. Because the renderer accepts arbitrary camera poses, each \emph{camera rig} was
simulated by moving the six cameras to mounting positions assumed for a vehicle platform (Table~\ref{tab:gap}, Fig.~\ref{fig:rigpos}). The
camera intrinsics, the vehicle body, the vehicle dynamics, and the controller remained unchanged. Each trajectory was delivered
0.2\,s after its request: the \mbox{160--190\,ms} of the automotive computer~\cite{edgeblog}, rounded up to the 0.1\,s
simulation step.

\begin{figure*}[t]
\centering
\includegraphics[width=\textwidth]{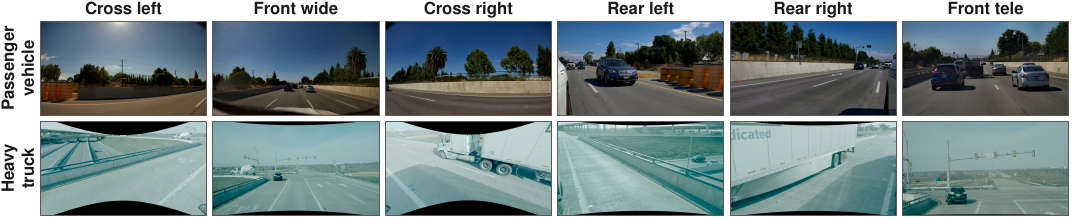}
\caption{\textbf{Real camera images.} The six camera inputs of the model for a passenger vehicle of
PhysicalAI-AV~\cite{physicalai} (top) and the heavy truck of TruckDrive~\cite{truckdrive} (bottom), whose front camera
has a 60$^\circ$ field of view instead of 120$^\circ$.}
\label{fig:real}
\end{figure*}

The model was also evaluated in open loop on real recordings of a heavy truck~\cite{truckdrive}, whose cameras were
assigned to the six camera inputs of the model by viewing direction (Fig.~\ref{fig:real}).

\begin{table}[t]
\caption{Released Alpamayo 2 Edge in closed loop by camera rig}
\label{tab:gap}
\centering
\footnotesize
\setlength{\tabcolsep}{2.3pt}
\begin{tabular}{@{}lcccccc@{}}
\toprule
 & Front cam. & & Scene & & At-fault & AlpaSim \\
Camera rig & ($x$, $z$) (m) & Scenes & score $\uparrow$ & $\Delta$ vs.\ car & rate $\downarrow$ & score (km) $\uparrow$ \\
\midrule
Car & 1.9, 1.3 & 101 & 0.953 & -- & 0.030 & 5.80 \\
Van & 2.6, 2.0 & 101 & 0.904 & $-0.049$ & 0.069 & 2.41 \\
Bus & 8.3, 2.6 & 101 & 0.698 & $-0.255$ & 0.267 & 0.55 \\
Truck & 5.0, 3.0 & 101 & 0.775 & $-0.178$ & 0.198 & 0.80 \\
\bottomrule
\end{tabular}

\vspace{2pt}
\parbox{\columnwidth}{\scriptsize $x$: ahead of the rear axle. $z$: above the ground. The cross and rear cameras move
with the front cameras. $\Delta$: paired difference in scene score. Car: passenger-vehicle rig.}
\end{table}

\section{Method}

KART consists of an adapter on the key-value cache and a training procedure without recordings from the target
vehicle.

\subsection{Adapter}
\label{sec:adapter}

Let $\mathbf{X}_\ell \in \mathbb{R}^{S \times D}$ denote the cached keys or values of layer $\ell$ for the $S$ prompt
tokens ($D = 1024$). The camera rig is described by $\mathbf{c} \in \mathbb{R}^{4}$: the offset of the front wide camera
from its passenger-vehicle mounting position and its downward pitch. The adapter replaces each cached tensor by
\begin{equation}
\tilde{\mathbf{X}}_\ell = \mathbf{X}_\ell + \bigl[(\mathbf{X}_\ell \mathbf{A}_\ell) \odot (\mathbf{1} +
\boldsymbol{\gamma}_\ell(\mathbf{c})) + \boldsymbol{\beta}_\ell(\mathbf{c})\bigr]\, \mathbf{B}_\ell ,
\label{eq:adapter}
\end{equation}
where $\mathbf{A}_\ell \in \mathbb{R}^{D \times r}$ and $\mathbf{B}_\ell \in \mathbb{R}^{r \times D}$ are low-rank
matrices, separate for keys and values, $\odot$ is the element-wise product applied to every token, and $\mathbf{1}$ is
the vector of ones. A two-layer perceptron maps $\mathbf{c}$ to the scales $\boldsymbol{\gamma}_\ell \in \mathbb{R}^{r}$
and shifts $\boldsymbol{\beta}_\ell \in \mathbb{R}^{r}$ of a feature-wise linear modulation (FiLM)~\cite{film}. $\mathbf{B}_\ell$ and the output layer of the
perceptron are initialized to zero, so the untrained adapter is the identity. With rank $r = 32$, the adapter has
4.13M parameters, 0.16\% of the model. The correction is computed once per call and added in place to the cache buffers,
so it also applies when the action expert is executed as a captured CUDA graph. It required 4.2\,ms of a 307\,ms inference call on an RTX PRO 6000 GPU and extended an accelerated call on an RTX 5080 GPU by 2.8\%. The adapter is not applied to the passenger-vehicle
rig on which the model was trained.

\subsection{Training States}
\label{sec:states}

Training requires observations in the target camera rig, and the simulator provides them without recordings from the
target vehicle. For \emph{rendered states}, the ego vehicle follows its recorded path on training scenes while the
simulator renders the cameras in another rig, and the model input is stored once per second. For \emph{closed-loop
states}, the released model drives the training scenes with the target rig, and its inputs are stored in the same way.
As in DAgger~\cite{dagger}, these states include the deviations from the recorded path that the policy itself produces. Both are referred to as \emph{simulated states}. Real recordings from a target vehicle can be added when available.

\subsection{Best-of-$N$ Targets}
\label{sec:target}

Each state has a reference path: the recorded future trajectory for a rendered state, and for a closed-loop state a path that
returns to the recorded path within 3\,s and to the recorded speed within 2\,s. Both references derive from the
recorded passenger-vehicle drive, so the simulated states require no label from the target vehicle. The frozen model draws
$N = 8$ trajectory samples for the state, and the sample with the lowest displacement error to the reference over the
first 4\,s becomes the target. Selecting a model's own samples as fine-tuning targets follows closed-loop supervised
fine-tuning (CL-SFT)~\cite{road} and rejection sampling fine-tuning (RFT)~\cite{rft}. The adapter is trained with the flow-matching loss of the released model on the controls of
this target,
\begin{equation}
\mathcal{L} = \mathbb{E}_{t,\boldsymbol{\epsilon}}
\bigl\lVert \mathbf{v}_\theta\bigl(\mathbf{a}_t, t \mid \{\tilde{\mathbf{K}}_\ell,
\tilde{\mathbf{V}}_\ell\}_{\ell=1}^{L}\bigr) - \mathbf{u}_t \bigr\rVert^2 ,
\label{eq:loss}
\end{equation}
where $\mathbf{v}_\theta$ is the velocity field of the frozen action expert with parameters $\theta$, $\mathbf{a}_t$ is
the control sequence noised with Gaussian noise $\boldsymbol{\epsilon}$ at flow time $t$, and $\mathbf{u}_t$ is the
target velocity toward these controls. $\tilde{\mathbf{K}}_\ell$ and $\tilde{\mathbf{V}}_\ell$ follow~\eqref{eq:adapter},
and only the adapter is trained. For real recordings, the recorded trajectory is the target.

\section{Experiments}

\begin{table*}[t]
\caption{Adaptation to the truck rig: closed loop on the validation scenes and open loop on real truck recordings}
\label{tab:adapt}
\centering
\footnotesize
\setlength{\tabcolsep}{2.7pt}
\begin{tabular}{@{}llccccccccc@{}}
\toprule
 & & & \multicolumn{5}{c}{Closed loop, truck rig} & \multicolumn{3}{c}{TruckDrive (m) $\downarrow$} \\
\cmidrule(lr){4-8} \cmidrule(l){9-11}
 & Trainable & Truck & & Scene & & At-fault & & & ADE, & \\
Method & parameters & recordings & Scenes & score $\uparrow$ & $\Delta$ vs.\ released & collision $\downarrow$ &
Off-road $\downarrow$ & ADE & disjoint & minADE$_6$ \\
\midrule
Released model & -- & -- & 101 & 0.775 & -- & 0.119 & 0.079 & 4.07 & 4.67 & 2.65 \\
\midrule
Image reprojection & 0 & -- & 101 & 0.743 & $-0.032$ [$-0.112$, $+0.050$] & 0.158 & \textbf{0.069} & 3.65 & 4.17 & 2.48 \\
\midrule
Action expert, SFT & 0.2B & \checkmark & 101 & 0.751 & $-0.024$ [$-0.097$, $+0.049$] & 0.069 & 0.129 & 2.60 & 2.71 & \textbf{1.36} \\
Action expert, \mbox{best-of-$N$} targets & 0.2B & -- & 101 & 0.816 & $+0.041$ [$-0.005$, $+0.091$] & 0.069 & 0.079 & 3.61 & 4.02 & 2.62 \\
Das \emph{et al.}~\cite{dastruck}, adapt stage & 0.2B & \checkmark & 101 & 0.758 & $-0.017$ [$-0.097$, $+0.066$] & 0.089 & 0.089 & 2.87 & 2.94 & 1.43 \\
Das \emph{et al.}~\cite{dastruck}, with FVS & 0.2B + 7.3M & \checkmark & 101 & 0.578 & $-0.198$ [$-0.294$, $-0.105$] & 0.168 & 0.139 & \textbf{2.23} & \textbf{2.64} & 1.70 \\
\midrule
KART, simulation only & 4.1M & -- & 101 & 0.821 & $+0.046$ [$-0.012$, $+0.106$] & \textbf{0.050} & 0.089 & 3.62 & 3.90 & 2.68 \\
KART, with truck recordings & 4.1M & \checkmark & 101 & \textbf{0.827} & $+0.052$ [$-0.006$, $+0.114$] & 0.059 & \textbf{0.069} & 2.56 & 2.69 & 1.42 \\
\bottomrule
\end{tabular}

\vspace{2pt}
\parbox{\textwidth}{\scriptsize $\Delta$: paired difference in scene score with its 95\% confidence interval, on the
validation scenes in the first run. ADE, disjoint: on the 209 instants from recordings none of whose scenes were used
for training. Truck recordings: TruckDrive in the training data. SFT: supervised fine-tuning on recorded trajectories. FVS: Flow
Velocity Steering. Das \emph{et al.}: reimplemented on Alpamayo 2 Edge.}
\end{table*}

\subsection{Setup}
\label{sec:setup}

\textbf{Scenes.} The methods were compared in closed loop on 101 \emph{validation scenes} of the AlpaSim suite
public\_2601, and 157 other scenes of the suite serve as \emph{test scenes}. The training states come from 150 other
scenes of the suite: 1{,}717 rendered states in three rigs (truck, passenger-vehicle rig raised by 0.8\,m to an intermediate height, and truck with the
front cameras pitched down by 6$^\circ$) and 962 closed-loop states with the truck rig. TruckDrive~\cite{truckdrive}
contains real recordings of a heavy truck whose camera rig is not among the simulated rigs (its front camera has a
60$^\circ$ field of view instead of 120$^\circ$). Of its scenes, 451 were used for training and 875 instants of 255
other scenes for evaluation, 209 of them from recordings without training scenes (the disjoint recordings). In-house recordings of a passenger
vehicle with a different camera configuration provide 1{,}717 test instants of 27 sequences.

\textbf{Compared methods.} \emph{Image reprojection} warps every frame to the passenger-vehicle viewpoint with the camera
calibration, assuming a ground plane near the ego vehicle. \emph{Supervised fine-tuning} (SFT) updates the 0.2B
action expert on the recorded trajectories of the rendered states and of TruckDrive, that is, open-loop behavior
cloning~\cite{road}. The same action expert was also fine-tuned on \mbox{best-of-$N$} targets. KART was trained on the simulated states together with 800
TruckDrive instants (with truck recordings), and also on the simulated states alone (simulation only). The
adapt-then-steer strategy of Das \emph{et al.}~\cite{dastruck}, its adapt stage on truck recordings and FVS, was
reimplemented on Alpamayo 2 Edge, since their code is not released and they adapted Alpamayo~1.5.

\textbf{Metrics.} Rollouts are scored with the aggregation of AlpaSim. Scoring ends at the first collision, at the first
off-road event, or when the ego vehicle deviates by 4\,m or more from the recorded path. The \emph{scene score} is 0 if
scoring ended with an at-fault event (a front or lateral collision or an off-road event). Otherwise, it is the route
progress divided by 0.8 and capped at 1. The at-fault collision rate and the off-road rate are the fractions of scenes
in which scoring ended with that event. Their sum is the at-fault rate. The \emph{AlpaSim score} is the distance driven
per at-fault event (km).

In open loop, the average displacement error (ADE) of the first trajectory sample and the minimum over six samples
(minADE$_6$) are computed over 6.4\,s, with one random seed per instant shared by all methods. Differences are paired,
with 95\% bootstrap confidence intervals over scenes (over sequences for the in-house recordings).

\textbf{Implementation details.} The reasoning trace was fixed to the special token in all conditions, which removes the
variance of sampled text (with the released reasoning, the passenger-vehicle and truck rigs achieved scene scores of 0.939 and 0.777). Each
validation scene was driven once for most methods and each test scene three times, with different seeds. The cameras
were rendered at $950 \times 540$ pixels. The adapter was trained for one epoch (3{,}479 states) with AdamW, a learning
rate of $3 \times 10^{-4}$, and eight noise samples per state, which required 26\,min on one RTX PRO 6000 GPU. Code and
adapter weights will be released.

\subsection{Cross-Rig Domain Gap}
\label{sec:gap}

\begin{figure*}[t]
\centering
\includegraphics[width=\textwidth]{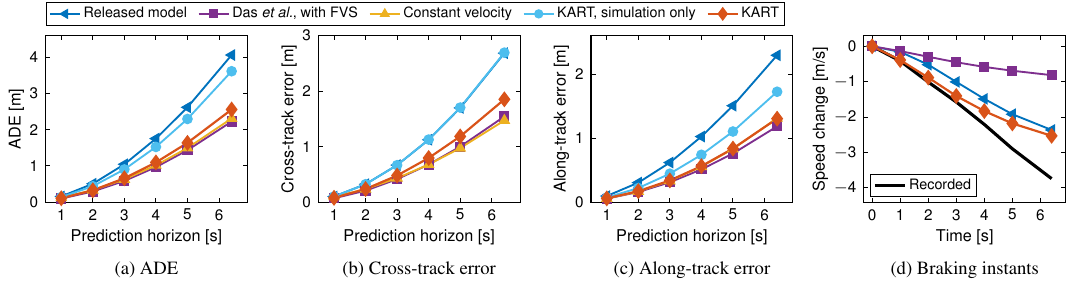}
\caption{\textbf{Open loop on real truck recordings.} (a)--(c) Errors of the first trajectory sample on 875 instants,
where SFT (not drawn, 2.60\,m at 6.4\,s) nearly coincides with KART (2.56\,m). (d) Speed change from the
start, averaged over 0.5\,s, on the 72 instants where the recording decelerates by 1.5\,m/s or more (Das \emph{et al.}: reimplemented on Alpamayo 2 Edge).}
\label{fig:td}
\end{figure*}

The scene score was lower with every other rig than with the passenger-vehicle rig, and lowest with the bus rig, whose cameras are mounted farthest forward (Table~\ref{tab:gap}). The truck rig lowered it from 0.953 to 0.775 ($-0.178$ [$-0.259$,
$-0.103$]). At-fault events occurred in 20 scenes instead of 3: 10 front collisions, 6 of them below 8\,m/s and 4 at
15\,m/s or more, 8 off-road events, half of them in right turns initiated too early, and 2 lateral collisions.

On the real truck recordings, the ADE of the released model was 4.07\,m, above the 2.31\,m of a constant-velocity
baseline, with a cross-track error (distance to the recorded path) of 2.69\,m and an along-track error of 2.29\,m
(Fig.~\ref{fig:td}(a)--(c)).

\subsection{Adaptation to the Truck Rig}
\label{sec:adapt}

\textbf{Image reprojection.} Warping each frame to the passenger-vehicle viewpoint did not improve closed-loop driving
(Table~\ref{tab:adapt}). On TruckDrive, it lowered the ADE from 4.07\,m to 3.65\,m ($-0.41$ [$-0.56$, $-0.27$]).

\textbf{Supervised fine-tuning.} Fine-tuning the action expert on recorded trajectories reduced the ADE on the real truck
recordings by 36\% but did not raise the scene score ($-0.024$). The off-road rate increased and progress decreased ($-0.028$
[$-0.045$, $-0.016$]), with 11.8\,m less distance driven per scene. With the passenger-vehicle rig, the fine-tuned expert also lowered
the scene score ($-0.045$ [$-0.093$, $-0.004$] on 51 scenes). The reimplemented adapt stage of Das
\emph{et al.}, fine-tuning on the truck recordings alone, likewise did not raise the scene score and lowered progress by
0.011. FVS lowered the scene score by 0.198, with at-fault collision and off-road rates
of 0.168 and 0.139.

{\boldmath\textbf{\mbox{Best-of-$N$} targets.}} With these targets, fine-tuning the same expert achieved a scene score of 0.816
($+0.041$) with 0.9\,m less distance driven per scene. KART, trained on these targets and the TruckDrive recordings with 2\% of
the expert's parameters, achieved the highest scene score among the compared methods, 0.827 ($+0.052$ [$-0.006$, $+0.114$]), and an at-fault collision
rate of 0.059 instead of 0.119 at unchanged progress ($-0.006$). The expert and the adapter thus both achieved higher scene
scores with \mbox{best-of-$N$} targets (0.816 and 0.827) than with recorded trajectories (0.751) or reference paths (0.705,
Section~\ref{sec:ablation}). The same adapter, trained to match the velocity field of the same state rendered with the passenger-vehicle rig,
did not achieve a higher scene score than the released model (0.759 versus 0.786 on 50 scenes).

\begin{figure*}[t]
\centering
\includegraphics[width=\textwidth]{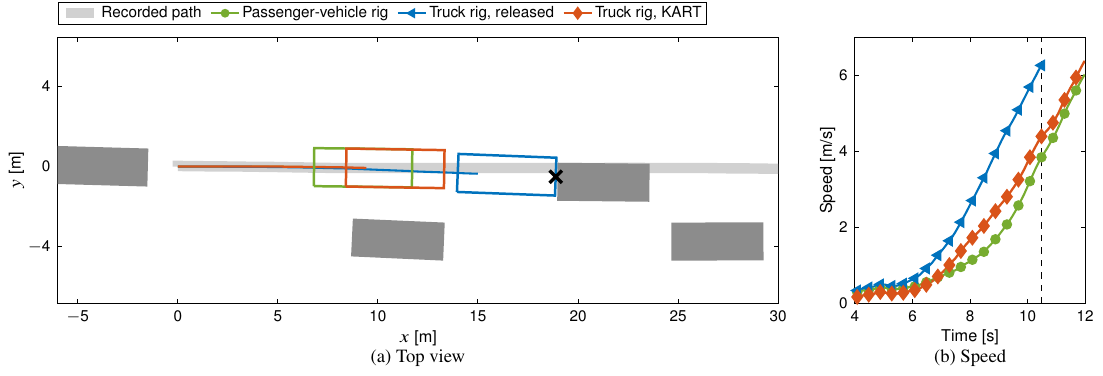}
\caption{\textbf{Closed-loop example with the truck rig on a test scene.} As the lead vehicle (gray boxes: road users)
started from standstill, the released model accelerated faster than the lead vehicle and collided with it (cross: point
of contact, dashed line: time of contact), whereas KART and the passenger-vehicle rig followed at lower speeds. Outlines
mark the ego vehicle of each run at the time of the collision.}
\label{fig:qual}
\end{figure*}

\begin{table}[t]
\caption{Unseen camera rigs and vehicles}
\label{tab:unseen}
\centering
\footnotesize
\setlength{\tabcolsep}{4pt}
\begin{tabular}{@{}lccc@{}}
\toprule
 & Released & KART & $\Delta$ \\
\midrule
\multicolumn{4}{@{}l}{\emph{Closed loop, scene score $\uparrow$}} \\
Van & 0.904 & \textbf{0.917} & $+0.013$ [$-0.012$, $+0.045$] \\
Van, test scenes & 0.857 & \textbf{0.859} & $+0.003$ [$-0.028$, $+0.036$] \\
Bus & 0.698 & \textbf{0.803} & $+0.105$ [$+0.041$, $+0.175$] \\
Bus, test scenes & 0.657 & \textbf{0.710} & $+0.054$ [$+0.017$, $+0.093$] \\
\midrule
\multicolumn{4}{@{}l}{\emph{Open loop, ADE (m) $\downarrow$}} \\
Van, rendered & 1.98 & \textbf{1.90} & $-0.07$ [$-0.25$, $+0.10$] \\
Bus, rendered & 2.91 & \textbf{2.59} & $-0.32$ [$-0.68$, $-0.04$] \\
Real passenger vehicle & 1.99 & \textbf{1.78} & $-0.21$ [$-0.24$, $-0.17$] \\
\bottomrule
\end{tabular}

\vspace{2pt}
\parbox{\columnwidth}{\scriptsize $\Delta$: paired difference with its 95\% confidence interval. Closed loop on the
101 validation scenes and on the 157 test scenes averaged over three runs. KART: trained with truck recordings.}
\end{table}

\textbf{Test scenes.} Averaged over three runs per scene on the 157 test scenes, KART raised the scene score from 0.670
to 0.732 ($+0.062$ [$+0.025$, $+0.103$]) and lowered the at-fault collision rate from 0.144 to 0.096 ($-0.049$
[$-0.083$, $-0.019$]) with a progress reduction of 0.010. The scene score increased in each individual run ($+0.074$, $+0.060$, and
$+0.053$). The passenger-vehicle rig achieved a scene score of 0.902 on these scenes, so KART recovered 27\% [12\%, 42\%] of the gap of the truck rig.
Over the three runs, at-fault events decreased from 149 to 117, and the largest part of the difference was attributable to front collisions at 5\,m/s or more (28 versus 13). Fig.~\ref{fig:qual} shows such a test scene. When the lead
vehicle started from standstill, the released model accelerated faster than the lead vehicle and collided with it at
6.3\,m/s, whereas KART and the passenger-vehicle rig followed at 4.4 and 3.8\,m/s. The released model collided with the
lead vehicle in all three runs of this scene, and KART caused no at-fault event in any of them.

\textbf{Real truck recordings.} KART reduced the ADE on TruckDrive from 4.07\,m to 2.56\,m ($-1.51$ [$-1.72$, $-1.32$], 37\%,
Fig.~\ref{fig:td}(a)), in both the cross-track ($-0.83$\,m) and the along-track error ($-0.99$\,m, Fig.~\ref{fig:td}(b), (c)),
and from 4.67\,m to 2.69\,m on the disjoint recordings (42\%). This was comparable to SFT of the entire action expert
(2.60\,m and 2.71\,m). The reimplemented adapt-then-steer strategy of Das \emph{et al.}~\cite{dastruck} reached a
lower ADE, 2.23\,m, and was comparable to KART on the disjoint recordings (2.64\,m versus 2.69\,m, $-0.06$ [$-0.36$, $+0.29$]).
Where the recording decelerated by 1.5\,m/s or more (72 instants), its trajectories decelerated by 0.8\,m/s at 6.4\,s, compared with 2.5\,m/s for KART and 3.7\,m/s in the recording
(Fig.~\ref{fig:td}(d)). Scaling the speed of the released model's trajectories by the best constant factor (0.98)
yielded 4.04\,m.

\textbf{Without truck recordings.} Trained in simulation alone, KART achieved a scene score of 0.821 in closed loop,
comparable to KART trained with truck recordings (0.827), and lowered the at-fault collision rate from 0.119 to 0.050 ($-0.069$
[$-0.129$, $-0.010$]). Averaged over three runs on the test scenes, it raised the scene score from 0.670 to 0.712
($+0.042$ [$+0.002$, $+0.084$]) and lowered the at-fault collision rate from 0.144 to 0.100.
On TruckDrive, it reduced the ADE by 11\% (17\% on the disjoint recordings).

\subsection{Unseen Camera Rigs}
\label{sec:unseen}

\begin{figure*}[t]
\centering
\includegraphics[width=\textwidth]{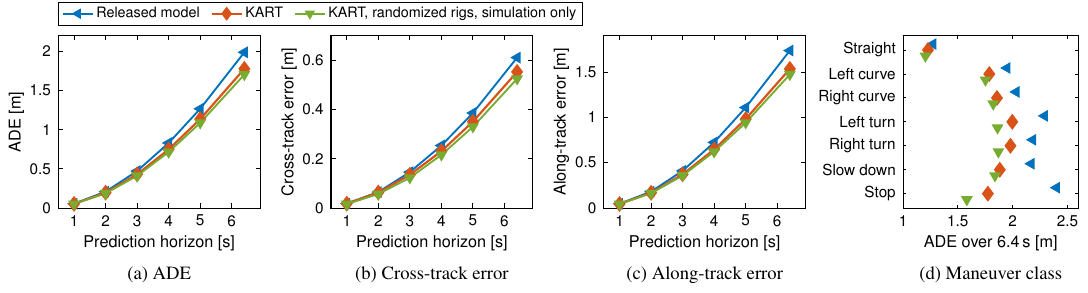}
\caption{\textbf{Open loop on the real passenger vehicle with a different camera configuration.} (a)--(c) Errors of the
first trajectory sample on 1{,}717 instants. (d) ADE over 6.4\,s by maneuver class.}
\label{fig:inhouse}
\end{figure*}

In open loop on rendered states of held-out scenes, KART lowered the ADE with the bus rig (Table~\ref{tab:unseen}). In closed loop with the bus rig, averaged over three runs on the test scenes, it raised the
scene score from 0.657 to 0.710 ($+0.054$ [$+0.017$, $+0.093$]), recovering 22\% [7\%, 37\%] of the gap to the
passenger-vehicle rig, and lowered the at-fault collision rate from 0.149 to 0.115 with a progress reduction of 0.008. On the validation scenes, it raised the scene score by 0.105 [$+0.041$, $+0.175$]
and lowered the at-fault collision rate from 0.139 to 0.059. On 1{,}717 instants of a real passenger vehicle with a different camera configuration, KART lowered the ADE
from 1.99\,m to 1.78\,m ($-0.21$ [$-0.24$, $-0.17$], 11\%, Fig.~\ref{fig:inhouse}(a)). The ADE decreased in every maneuver class, most where the recording stops (2.40\,m to 1.77\,m, Fig.~\ref{fig:inhouse}(d)). KART was also trained with twelve additional rigs, sampled at
random in position, pitch, and field of view (a fifth entry of $\mathbf{c}$), three of them within 0.6\,m of the van
or bus cameras. This variant achieved a lower ADE than KART on the rendered van and bus rigs (by 0.08 and 0.10\,m) and
reduced the ADE on the real passenger vehicle by 15\% instead of 11\%, but it yielded a higher ADE on TruckDrive ($+0.12$\,m) and a scene score of 0.819 in closed loop with the truck rig on the validation scenes. Trained in simulation alone, it lowered the ADE on the real passenger vehicle by 14\% ($-0.28$ [$-0.32$, $-0.24$]).

\subsection{Ablation Study}
\label{sec:ablation}

\begin{table}[t]
\caption{Ablation of KART with the truck rig}
\label{tab:ablation}
\centering
\footnotesize
\setlength{\tabcolsep}{4pt}
\begin{tabular}{@{}lccc@{}}
\toprule
 & \multicolumn{2}{c}{TruckDrive, ADE (m) $\downarrow$} & Scene \\
\cmidrule(lr){2-3}
Variant & All & Disjoint & score $\uparrow$ \\
\midrule
KART, with truck recordings & \textbf{2.56} & \textbf{2.69} & \textbf{0.827} \\
Reference paths as targets & 2.66 & 2.95 & 0.705 \\
Without closed-loop states & 2.74 & 2.89 & 0.822 \\
\midrule
Released model, 10\% slower & -- & -- & 0.569 \\
\bottomrule
\end{tabular}

\vspace{2pt}
\parbox{\columnwidth}{\scriptsize Disjoint: as in Table~\ref{tab:adapt}. Scene score: closed loop with the truck rig on
101 validation scenes in the first run (released model 0.775). 10\% slower: every trajectory of the released model
driven at 0.9 times its speed along the same path. --: not run.}
\end{table}

Using reference paths instead of \mbox{best-of-$N$} targets lowered the scene score of KART to 0.705 ($-0.122$
[$-0.208$, $-0.039$]) and its progress by 0.030, and raised its ADE on TruckDrive by 0.10\,m (Table~\ref{tab:ablation}). Without closed-loop states, the ADE increased by 0.18\,m, mainly in the cross-track error, and the scene score was 0.822. Without the rig condition, with rank 8 (1.03M parameters), or with truck recordings only, the ADE on TruckDrive remained comparable (2.55\,m, 2.61\,m, and 2.50\,m), and the scene score without the rig condition was 0.837 ($+0.009$ [$-0.001$, $+0.030$]). Driving
every trajectory of the released model 10\% slower along its path lowered the scene score to 0.569 ($-0.207$
[$-0.287$, $-0.120$]), with more rear-end collisions, so a uniform slowdown does not explain the gain of KART.

\section{Discussion}

The closed-loop performance of the released model degraded when only its cameras were moved to the mounting positions of
another vehicle platform. KART recovered part of
this loss without recordings from the simulated vehicles, raising the scene score on the test scenes by 0.062 with the
truck rig and by 0.054 with the unseen bus rig, 27\% and 22\% of their gaps to the passenger-vehicle rig.

In closed loop, image reprojection may have failed because a camera mounted 3\,m high and 3\,m farther forward observes different parts of the scene. Recorded demonstrations can be imperfect targets for a learned driving policy~\cite{qcsac}. A recorded trajectory is also one of several plausible futures, whereas the best of the model's own samples is a
trajectory that the model itself produces. This may explain why SFT, unlike KART, reduced the distance driven by 11.8\,m per scene and left the at-fault rate unchanged at 0.198, although both reduced the open-loop error by similar amounts. Open-loop evaluation
alone, as in~\cite{dastruck}, would not have distinguished these two methods and would have ranked the reimplemented
FVS of~\cite{dastruck} first, although it lowered the scene score.

Only the camera positions of a vehicle platform were simulated, with the body, dynamics, and blind spots of the
passenger vehicle, so the truck and bus cameras were located ahead of its front bumper. Truck dynamics (7.3\,t, 4.19\,m wheelbase,
0.25\,s steering delay) and a controller with delay compensation, tested with the truck rig, changed neither the scene
score of the released model nor the gain of KART beyond the run-to-run variation. The quality of neural rendering degrades away from the recorded viewpoints, which may contribute to the measured gap, but on real truck recordings the released model was
also less accurate than a constant-velocity baseline, and KART trained in simulation alone reduced the error there.
On these highway recordings, the error of KART remained higher than that of the baseline. Applied to the passenger-vehicle rig, the adapter lowered
the scene score by 0.025. Front collisions at low speed close to the recorded path and turns initiated too early largely
persisted and are left for future work. On 100 additional scenes, each driven once, in which the released model had only one
front collision at 5\,m/s or more, KART did not change the scene score (0.700 versus 0.706). Validation scenes were
driven once for most methods, and differences of a few hundredths there are within the run-to-run variation (two runs
of the released model achieved scene scores of 0.775 and 0.800). The reasoning trace was fixed, and a single model was studied in a single simulator.

\section{Conclusion}

Moving the cameras of the released Alpamayo 2 Edge from the passenger-vehicle rig to that of a truck lowered its
closed-loop scene score on the validation scenes from 0.953 to 0.775, and neither image reprojection nor supervised fine-tuning restored it.
KART corrects the cache attended to by the frozen action expert and is trained on the model's own best samples. Trained
also on recordings of another truck, it raised the scene score on the test scenes from 0.670 to 0.732 with the truck
rig and from 0.657 to 0.710 with an unseen bus rig, and reduced the displacement error on held-out scenes of that
truck by 37\% and on a real passenger vehicle with a different camera configuration by 11\%. Trained in simulation alone, it raised the
scene score on the test scenes from 0.670 to 0.712, and with randomized rigs it reduced the error on that vehicle by 14\%.
The transfer to other driving VLAs remains to be investigated.

\bibliographystyle{IEEEtran}
\bibliography{refs}

\end{document}